\documentclass[letterpaper]{article}
\usepackage[preprint]{aaai2027}

\usepackage[hyphens]{url}
\usepackage{graphicx}
\usepackage{natbib}
\usepackage{caption}
\usepackage{amsmath}
\usepackage{amssymb}
\usepackage{booktabs}

\title{LOD-Grasp: Language-Aligned Diffusion with Part-Orientation Conditioning\\
for Task-Oriented Grasping}

\author{
Yupeng Zhou\textsuperscript{\rm 1},
Deyun Qin\textsuperscript{\rm 1},
Hanqian Luo\textsuperscript{\rm 1,2},
Zezhi Liu\textsuperscript{\rm 1,3},
Shuaijie Li\textsuperscript{\rm 1},
Yongchun Fang\textsuperscript{\rm 1}\corresponding
}
\affiliations{
\textsuperscript{\rm 1}Nankai University, Tianjin, China\\
\textsuperscript{\rm 2}The Hong Kong Polytechnic University, Hong Kong, China\\
\textsuperscript{\rm 3}Zhongguancun Academy, Beijing, China
}

\begin{document}
\maketitle

\begin{abstract}
Task-oriented grasping requires more than physical stability: for many tools, contacting the wrong functional part or adopting an incompatible orientation can render a stable grasp unusable. However, existing language-guided methods mainly infer grasp regions, while task-relevant orientations are obtained from demonstrations, retrieval, or post-hoc filtering, limiting explicit language control. We formulate this problem as language-guided 6-DoF grasp generation jointly conditioned on the target functional part and task-relevant orientation. In this paper, we propose \textbf{LOD-Grasp} (Language-Aligned Part-Orientation-Conditioned Diffusion for Grasping), a two-stage framework that first learns a controllable grasp prior from structured part-orientation descriptions through conditional diffusion with explicit direction guidance. It then uses a LoRA-adapted LLM to map free-form task instructions into the learned condition space. We also introduce \textbf{POAGraspNet}, a dataset containing 205 object instances and 140K 6-DoF grasps generated in simulation, with annotations linking manipulation tasks to functional parts and compatible orientations. Across simulation and real-world robot experiments, LOD-Grasp achieves orientation success rates of 91.96\% and 92.50\%, respectively, outperforming all compared baselines and demonstrating strong sim-to-real generalization.
\end{abstract}

\begin{links}
    \link{Project Page}{https://nkrobotlab.github.io/LOD-Grasp/}
\end{links}

\section{Introduction}

\begin{figure}[t]
\centering
\includegraphics[width=\columnwidth]{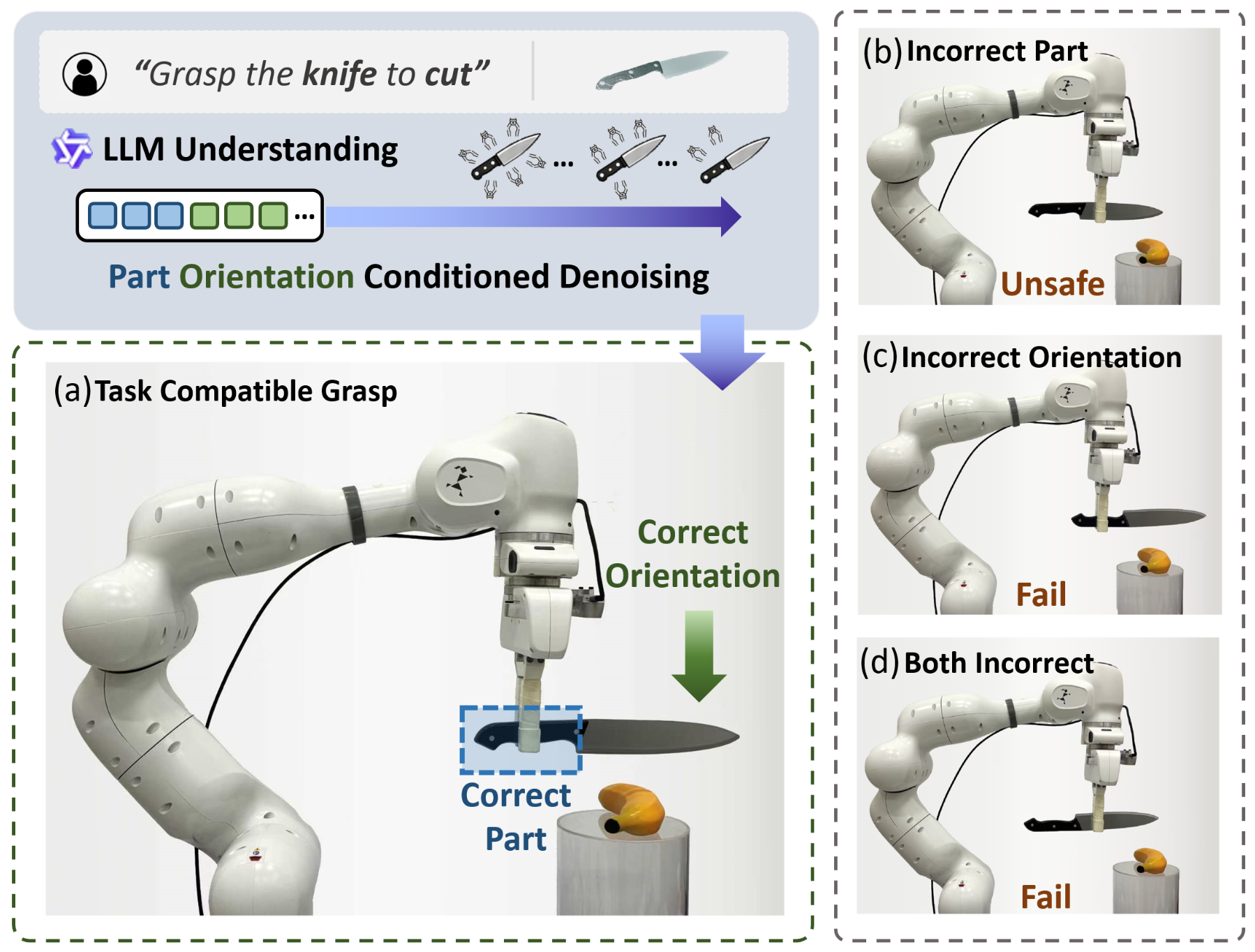}
\caption{Joint part-orientation control for task-oriented grasping.
For the instruction "Grasp the knife to cut", grasping the handle with a task-compatible orientation yields an executable grasp, whereas an incorrect part, orientation, or both leads to unsafe or failed task execution.}
\label{fig:motivation}
\end{figure}

Task-oriented grasping (TOG) requires robots to generate physically stable grasps suitable for downstream manipulation, making it central to robotic tool use and service tasks \citep{murali2021taskgrasp,tang2023graspclip}. For many tools, such as knives and claw hammers, task success depends on both the grasped functional part and the grasp orientation. As shown in Figure~\ref{fig:motivation}, satisfying only one constraint can yield a physically stable yet task-incompatible grasp. This observation raises a critical question: how can a robot infer the target functional part and required grasp orientation from a free-form instruction and directly generate a corresponding 6-DoF grasp?

Existing language-guided TOG methods have substantially improved task-relevant part selection and semantic generalization. TaskGrasp and GraspGPT model semantic relations among objects, tasks, and grasps \citep{murali2021taskgrasp,tang2023graspgpt}, while LERF-TOGO, Lan-grasp, and ShapeGrasp use foundation models such as CLIP, GPT-4, and SAM for task-relevant part reasoning and localization \citep{rashid2023lerftogo,mirjalili2023langrasp,li2024shapegrasp}. However, these methods primarily focus on identifying task-relevant grasp regions, without explicitly modeling the grasp orientation required for downstream manipulation. Consequently, a grasp may contact the correct functional part yet remain task-incompatible due to an inappropriate orientation.

Recent studies have begun to incorporate grasp orientation more explicitly. RTAGrasp and GRIM generate task-oriented grasps by retrieving, aligning, and transferring grasp constraints from prior object-task experiences \citep{dong2025rtagrasp,shailesh2026grim}. HGDiffuser extracts contact regions and wrist orientations from human demonstrations to condition diffusion-based grasp generation \citep{huang2025hgdiffuser}. Retrieval based methods depend on sufficient experience coverage and accurate cross-instance alignment, while demonstration-based approaches require task-specific demonstrations to specify orientation and part constraints. Methods that rank or filter task agnostic grasp candidates face a different limitation: if no candidate includes the required orientation or part, post-hoc selection cannot produce a task-compatible grasp.

For many rigid tools, task-relevant functional parts and grasp orientations exhibit consistent category level regularities across instances. Leveraging these regularities, we formulate TOG as 6-DoF grasp generation jointly conditioned on the target functional part and grasp orientation, and propose LOD-Grasp, a two-stage language-guided framework. Stage I, Part-Orientation Prior Learning, learns a controllable grasp prior from structured part-orientation descriptions using conditional diffusion. Stage II, Natural-Language Condition Alignment, freezes the Stage I grasp generator and uses a LoRA-adapted LLM to align free-form instructions with the learned condition space, enabling direct language control over the target functional part and grasp orientation. We also construct POAGraspNet, a dataset containing 205 object instances and 140K annotated 6-DoF grasps generated in simulation, linking manipulation tasks to functional parts and task-relevant orientations.

Across simulation and real-world experiments, LOD-Grasp consistently outperforms the compared methods in task-compatible grasp generation, substantially reducing orientation-incompatible grasps even with the correct functional part selected. Ablation studies verify the contributions of orientation conditioning, Stage I Part-Orientation Prior Learning, and Stage II Natural-Language Condition Alignment. Evaluations on novel instruction formulations and unseen real-world object instances further demonstrate the generalization capability of LOD-Grasp.

Our main contributions are as follows:
\begin{itemize}
    \item We propose LOD-Grasp, a two-stage framework combining structured grasp prior learning with natural-language condition alignment to enable joint language-guided control of the target functional part and grasp orientation.
    \item We introduce POAGraspNet, a dataset containing 205 object instances and 140K 6-DoF grasps generated in simulation, with annotations linking manipulation tasks to functional parts and task-relevant orientations.
    \item We conduct extensive simulation and real-world robot experiments, demonstrating accurate part-orientation control, reliable task-compatible grasping, and generalization to novel instructions and unseen object instances.
\end{itemize}

\section{Related Work}

\subsection{Task Agnostic 6-DoF Grasp Generation}

Task agnostic 6-DoF grasp generation aims to generate stable, collision-free, and executable grasps from visual or geometric observations. Large-scale datasets and benchmarks, including Dex-Net 2.0 and GraspNet-1Billion, have advanced data-driven grasp learning and large-scale evaluation \citep{mahler2017dexnet,fang2020graspnet}. 6-DOF GraspNet introduced a variational framework for grasp generation from point clouds, while Contact-GraspNet improved efficient grasp generation in cluttered scenes and AnyGrasp further enhanced robustness to unseen objects and depth noise \citep{mousavian2019graspnet,sundermeyer2021contact,fang2023anygrasp}. Complementary one-shot active-perception methods improve grasping performance by predicting task-oriented viewpoints before grasp-pose generation \citep{qin2026activeperception}. Recently, Grasp Diffusion Network and GraspGen used diffusion models to represent multimodal 6-DoF grasp distributions and incorporate collision guidance or discriminative scoring \citep{carvalho2024grasp,murali2026graspgen}. These methods provide strong foundations for stable grasp generation but mainly focus on geometric stability and executability, without considering whether grasps on different functional parts suit a specific downstream task. LOD-Grasp instead conditions grasp generation on both the target functional part and the task-relevant orientation.

\subsection{Language-Guided Task-Oriented Grasping}

Language-guided task-oriented grasping aims to generate grasp poses that support downstream manipulation from natural-language instructions. At the task level, related studies have investigated context-aware embodied decision-making \citep{luo2026context} and object-level manipulation planning using vision-language models and behavior trees \citep{luo2026towards}. At the grasp level, TaskGrasp, GraspCLIP, GraspGPT, and FoundationGrasp link tasks and grasps through task annotations, semantic knowledge, or foundation models, improving generalization to unseen concepts \citep{murali2021taskgrasp,tang2023graspgpt,tang2023graspclip,tang2025foundationgrasp}. 3DAPNet combines open-vocabulary affordance detection with language-conditioned generation to predict task-relevant regions and manipulation poses \citep{nguyen2024affordancepose}. Another line of work uses foundation models to identify functional parts. LERF-TOGO ranks generic grasp candidates according to text queries, Lan-grasp and ShapeGrasp use language reasoning to select task-relevant parts, and GraspMolmo predicts task-relevant grasp points with a vision-language model before matching them to stable 6-DoF candidates \citep{rashid2023lerftogo,mirjalili2023langrasp,li2024shapegrasp,deshpande2025graspmolmo}. Overall, these approaches have substantially improved semantic reasoning, but most use language primarily for region selection, candidate ranking, or position prompting, leaving task-relevant orientation implicit. In contrast, LOD-Grasp jointly models the target functional part and grasp orientation as generation conditions, enabling natural-language instructions to directly condition 6-DoF grasp generation.

\subsection{Orientation-Aware Grasping from Demonstrations and Retrieval}

Demonstrations and prior object-task examples can provide more explicit orientation constraints. RTAGrasp extracts task related grasp positions and directions from human grasping videos and transfers them to target objects through retrieval and visual correspondence \citep{dong2025rtagrasp}. GRIM further constructs a multi source object-task memory and transfers complete grasp poses through retrieval, feature alignment, and geometric refinement before matching them to stable task-agnostic candidates \citep{shailesh2026grim}. These retrieval based approaches rely on prior object-task experiences or conditioning examples, making performance dependent on experience coverage and cross-instance alignment. Candidate-based refinement also requires suitable stable grasps. By contrast, HGDiffuser directly conditions diffusion-based grasp generation on contact regions and wrist orientations from human demonstrations, avoiding large-scale post-hoc selection but still requiring task-specific demonstrations \citep{huang2025hgdiffuser}. LOD-Grasp instead represents category level functional parts and orientations as reusable learned conditions and accesses them through natural-language alignment, without retrieving matched examples or requiring additional demonstrations.

\section{Method}

\subsection{Problem Formulation}

We formulate language-guided task-oriented 6-DoF grasp generation as follows: Given an observed object point cloud $\mathbf{P} \in \mathbb{R}^{N\times 3}$ and a free-form natural-language instruction $T_n$, such as ``Grasp the knife to cut'', the model generates a set of parallel-jaw 6-DoF grasps $\mathcal{G}=\{g_k\}_{k=1}^{K}$ that are compatible with the functional part and task-relevant orientation implied by the instruction. Each grasp is represented as:
\begin{equation}
    g_k=(R_k,t_k)\in SE(3),\quad R_k\in SO(3),\quad t_k\in\mathbb{R}^3,
\end{equation}
where $R_k$ and $t_k$ denote the gripper rotation and translation, respectively.

For many tools, task compatibility depends on two complementary constraints: the target functional part $r$, specifying where~to~grasp, and the task-relevant orientation $o$, specifying how to orient the grasp for the intended manipulation. With joint condition $c=(r,o)$, we learn the conditional distribution for task-oriented grasp generation:
\begin{equation}
    p_{\theta}(g\mid\mathbf{P},c), \qquad c=(r,o).
\end{equation}
To provide explicit supervision for this conditional distribution, we propose LOD-Grasp, a two-stage framework that decouples controllable grasp prior learning from natural-language condition alignment. Stage I expresses the condition $c$ using a low ambiguity structured part-orientation phrase $T_s$, such as ``handle up''. Stage II aligns free-form natural-language instructions $T_n$ with the learned Stage I condition space to guide grasp generation. Specifically, the part condition $r$ is represented by semantic labels (e.g., ``handle''), while the orientation condition $o$ is represented by semantic directions (e.g., ``up''), defined in a category level canonical frame shared across aligned instances.

\subsection{POAGraspNet Dataset}

\begin{figure*}[t]
\centering
\includegraphics[width=\textwidth]{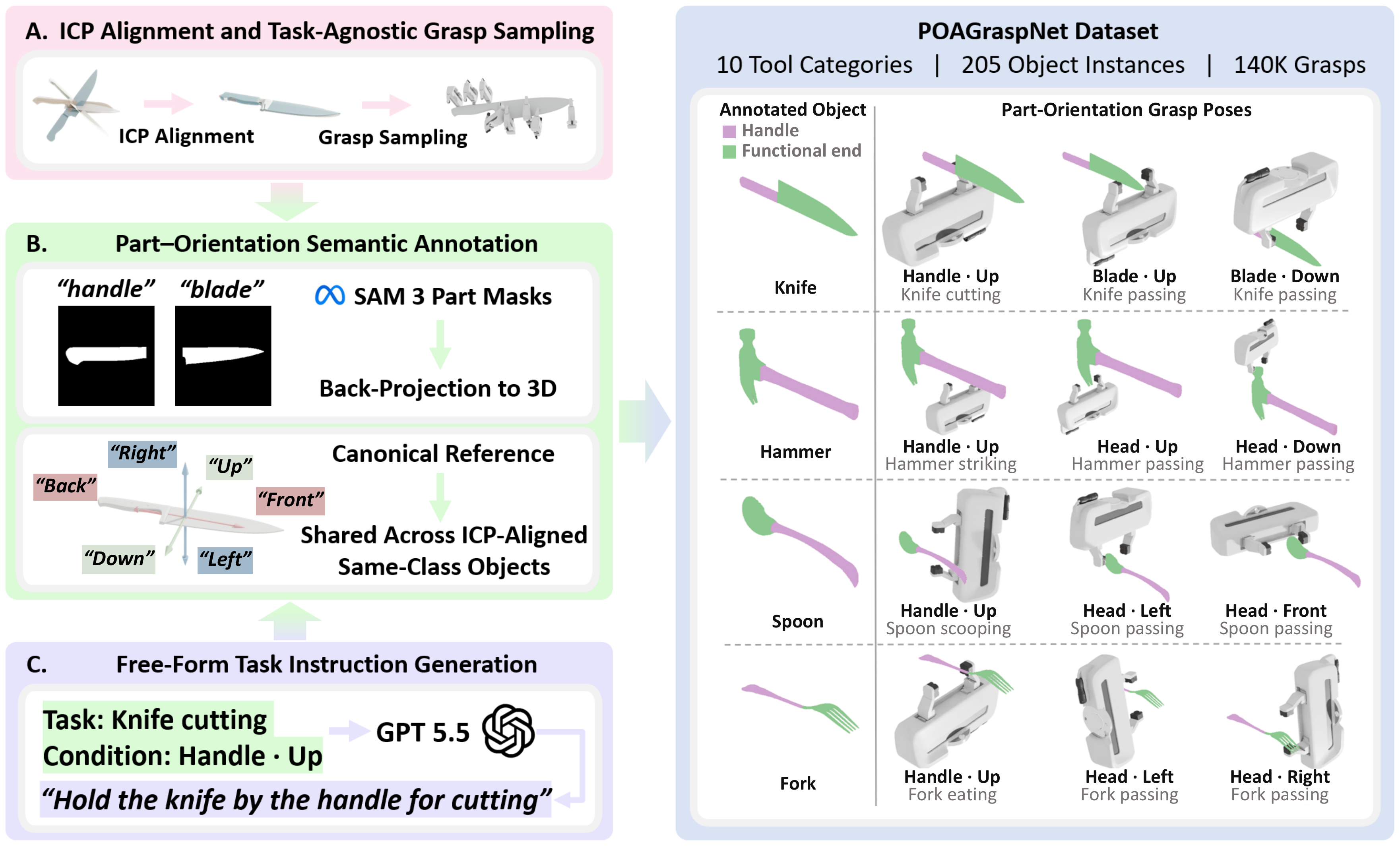}
\caption{Overview of POAGraspNet.
We align object instances to category-level canonical frames,
sample task-agnostic 6-DoF grasps, annotate functional parts and
semantic orientations, and pair each condition with free-form task
instructions.
On the right, we visualize representative part--orientation grasp
poses across different tool categories and tasks.}
\label{fig:dataset_pipeline}
\end{figure*}

\paragraph{Dataset overview.}
POAGraspNet contains 10 tool categories, 205 object instances, and 140K annotated 6-DoF grasps generated and validated in Isaac Sim~\citep{nvidia2026isaacsim}. Each manipulation task is represented by a target functional part $r$, a task-relevant orientation $o$, and a corresponding grasp set $\mathcal{G}_{(r,o)}$. Unlike existing task-oriented grasp datasets that primarily distinguish where to grasp for different tasks \citep{murali2021taskgrasp,tang2023graspgpt}, POAGraspNet explicitly represents task-relevant orientation as an additional grasp condition. Figure~\ref{fig:dataset_pipeline} summarizes the construction pipeline and representative part-orientation grasps of POAGraspNet.

\paragraph{Object preparation and semantic annotation.}
We collect 3D object models from Objaverse-XL \citep{deitke2023objaversexl} and normalize object scales within each tool category. We align each instance to a category reference using ICP \citep{besl1992method}, establishing a shared canonical frame for consistent orientation annotation. Functional parts are segmented with SAM 3 \citep{carion2025sam3} using semantic prompts such as ``handle'', and the masks are back-projected into 3D to obtain part annotations. Following the semantic orientation representation of SoFar \citep{qi2025sofar}, we use six semantic labels to describe task-relevant orientations: ``up'', ``down'', ``left'', ``right'', ``front'', and ``back''. Defined in the canonical frame, these labels are shared across aligned instances within each tool category.

\paragraph{Part-orientation grasp construction.}
For each object, we generate a set of 6-DoF grasp candidates following the grasp sampling procedure used in GraspGen \citep{murali2026graspgen}. Given a grasp $g$, let $\mathbf d_g$ and $\mathbf d_o$ denote its approach direction and the target semantic direction, respectively. For condition $(r,o)$, the corresponding grasp set is defined as:
\begin{equation}
    \mathcal{G}_{(r,o)}=\left\{g\in\mathcal{G}\mid C_r(g)=1,\ \mathbf d_g^{\top}\mathbf d_o\geq\cos\alpha\right\},
\end{equation}
where $C_r(g)$ indicates whether the grasp satisfies the target functional part constraint, and $\alpha$ denotes the orientation threshold. Each part-orientation condition is represented by a structured phrase $T_s$, such as ``blade down'', for Stage I prior learning. For Stage II, we use GPT-5.5 to generate free-form task instructions $T_n$ with varying levels of explicitness, from implicit commands such as ``Pass me the knife'' to instructions that explicitly specify the target functional part, the task-relevant orientation, or both. Each instruction is paired with its corresponding part-orientation condition to supervise natural-language condition alignment. To ensure dataset quality, we visually inspect the annotations and grasp sets and remove invalid samples.

\subsection{LOD-Grasp Framework}

\begin{figure*}[t]
\centering
\includegraphics[width=\textwidth]{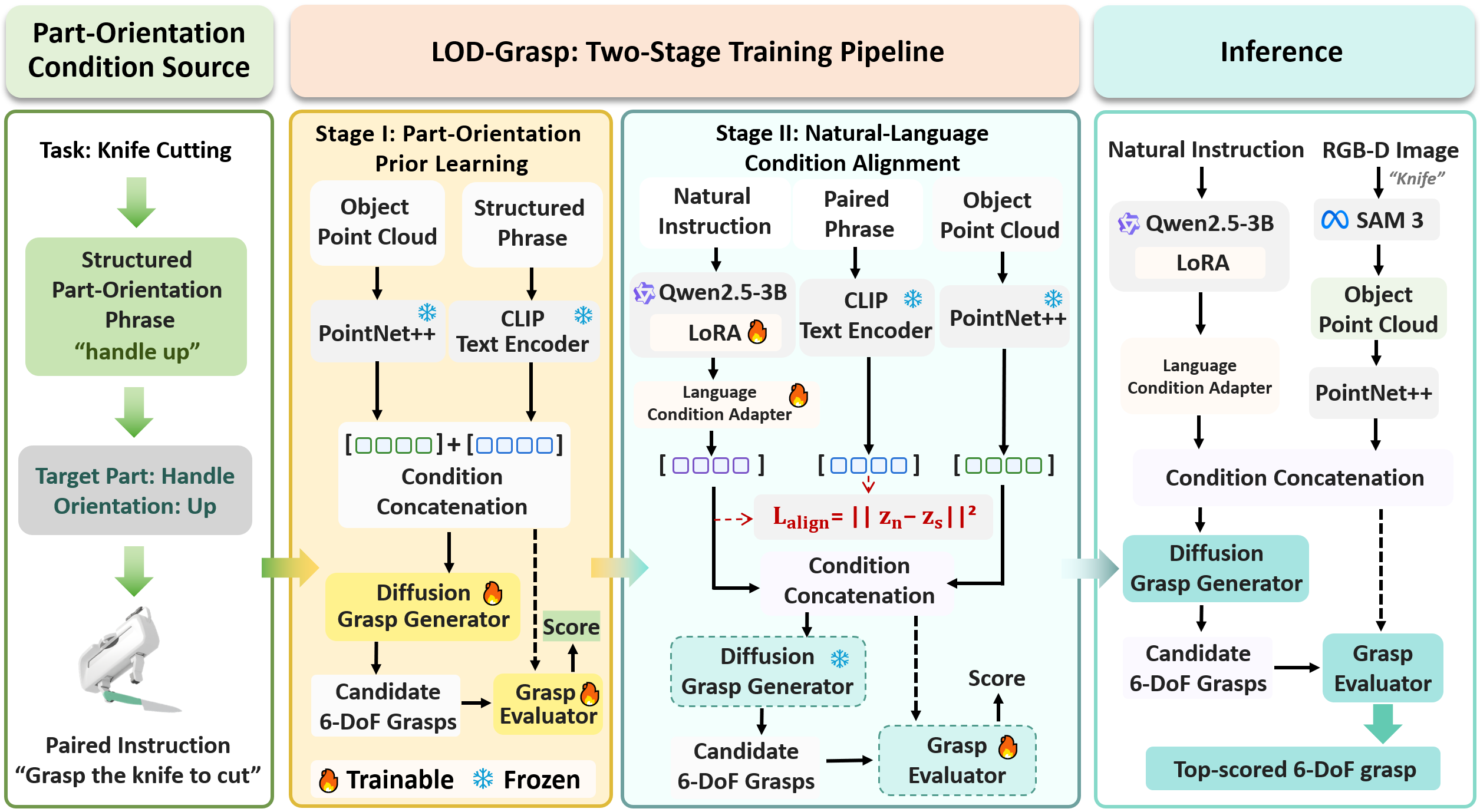}
\caption{
Pipeline of LOD-Grasp.
We first learn a controllable grasp prior from structured
part--orientation conditions and then align free-form task instructions
with the learned condition space.
At inference, the aligned representation conditions the diffusion
generator, and the evaluator ranks the generated 6-DoF grasps.
}
\label{fig:framework}
\end{figure*}

As shown in Figure~\ref{fig:framework}, LOD-Grasp follows a two-stage training strategy comprising Part-Orientation Prior Learning and Natural-Language Condition Alignment. Specifically, Stage I learns a controllable grasp prior from structured part-orientation conditions with explicit direction guidance. Stage II aligns free-form task instructions with the learned condition space. At inference, the diffusion generator produces grasp candidates conditioned on the aligned language representation, and a grasp evaluator uses the same representation to select the best grasp for the task.

\paragraph{Stage I: Part-Orientation Prior Learning.}
We first learn a controllable grasp prior from explicit, low-ambiguity part-orientation conditions using conditional diffusion with direction guidance. Free-form task instructions may not explicitly specify the required part or orientation, whereas structured phrases such as ``handle up'' and ``blade down'' provide both directly. Stage I can thus focus on learning the grasp prior, leaving free-form language understanding to Stage II.

Given an object point cloud $\mathbf{P}$ and a structured phrase $T_s$, a PointNet++ encoder \citep{qi2017pointnetpp} extracts geometric features, while a frozen CLIP ViT-B/32 text encoder \citep{radford2021clip} extracts the structured condition feature. A learnable projection maps the text feature into the language condition space, and both features jointly condition the diffusion grasp generator. For a ground-truth grasp $g_0$, separate DDPM schedulers perturb its translation and rotation representations \citep{ho2020ddpm}. The denoising network predicts the corresponding noise components $\widehat{\epsilon}_t$ and $\widehat{\epsilon}_r$, giving the denoising loss:
\begin{equation}
L_{\mathrm{denoise}}=\mathbb{E}\!\left[\left\|\epsilon_t-\widehat{\epsilon}_t\right\|_2+\left\|\epsilon_r-\widehat{\epsilon}_r\right\|_2\right].
\end{equation}

Rotation denoising supervises the full grasp rotation but does not directly constrain the task-relevant approach direction. To provide explicit directional supervision, we reconstruct the estimated clean rotation from the noisy rotation representation $x_t^r$ and predicted noise $\widehat{\epsilon}_r$ at timestep $t$, and compute the corresponding grasp approach direction as:
\begin{equation}
\widehat{x}_0^r=\frac{x_t^r-\sqrt{1-\bar{\alpha}_t^r}\,\widehat{\epsilon}_r}{\sqrt{\bar{\alpha}_t^r}},\qquad \widehat{\mathbf d}=R\!\left(\widehat{x}_0^r\right)\mathbf e_z,
\end{equation}
where $\bar{\alpha}_t^r=\prod_{s=1}^{t}\alpha_s^r$ is the cumulative product of the rotation diffusion schedule. Let $\mathbf d_{\mathrm{gt}}$ denote the approach direction of the ground-truth grasp. Since the training grasps already satisfy the annotated functional part and semantic-orientation constraints, their ground-truth approach directions are consistent with the corresponding task directions.

The direction loss is defined as:
\begin{equation}
L_{\mathrm{dir}}=\mathbb{E}\!\left[\bar{\alpha}_t^r\left(1-\frac{\widehat{\mathbf d}^{\top}\mathbf d_{\mathrm{gt}}}{\left\|\widehat{\mathbf d}\right\|_2\left\|\mathbf d_{\mathrm{gt}}\right\|_2}\right)\right].
\end{equation}
Multiplying by $\bar{\alpha}_t^r$ reduces the contribution of high-noise timesteps, where the reconstructed direction is less reliable. The denoising and direction losses are then combined to define the Stage I objective:
\begin{equation}
L_I=L_{\mathrm{denoise}}+L_{\mathrm{dir}}.
\end{equation}

\paragraph{Stage II: Language-Condition Alignment.}
Stage I learns a grasp prior from explicit part-orientation phrases. Stage II maps free-form instructions, which often specify only the task, into that condition space while keeping the point cloud encoder and diffusion grasp generator fixed. We use Qwen2.5-3B-Instruct \citep{yang2024qwen25}, adapted with LoRA \citep{hu2022lora}, to encode a natural-language instruction $T_n$. A projection layer and residual adapter, collectively termed the Language Condition Adapter, produce the language condition $z_n$. The feature alignment loss is:
\begin{equation}
L_{\mathrm{align}}=\left\|z_n-z_s\right\|_2^2.
\end{equation}
Here, $z_s$ is the alignment target obtained from $T_s$ by the frozen Stage I text branch.

\noindent Matching the two features alone, however, does not ensure that $z_n$ drives the frozen generator toward the intended part and orientation. We therefore pass $z_n$ through the Stage I generator and use the denoising and direction guidance losses to constrain its grasp behavior. Stage II is trained with:
\begin{equation}
L_{II}=w_{\mathrm{gen}}\left(L_{\mathrm{denoise}}+L_{\mathrm{dir}}\right)+w_{\mathrm{align}}L_{\mathrm{align}}.
\end{equation}
During training, the loss weighting initially favors feature alignment and gradually increases the contribution of the grasp-level constraints. This schedule first aligns the natural-language representation with the learned condition space and then enforces the grasp behavior established in Stage I.

\paragraph{Language-Conditioned Grasp Evaluator.}
The diffusion generator produces grasp candidates from the task condition, but their grasp quality and task compatibility can still differ. We use a separate evaluator to score each candidate based on the object geometry, grasp pose, and task condition. Given an object point cloud $\mathbf{P}$, a candidate grasp $g$, and a condition representation $z$, where $z=z_s$ in Stage I and $z=z_n$ in Stage II, the evaluator predicts:
\begin{equation}
    s_{\varphi}=f_{\varphi}(\mathbf{P},g,z).
\end{equation}
The evaluator is trained to favor grasps that satisfy both the target functional part and task-relevant orientation. Positive samples satisfy the geometric and task constraints. Negative samples include geometrically infeasible grasps and hard negatives that remain geometrically plausible but violate the target part or orientation. This encourages the evaluator to distinguish task compatibility rather than relying solely on geometric cues to judge grasp feasibility.

In Stage I, the evaluator is pretrained with structured part-orientation conditions. In Stage II, it is initialized from Stage I and adapted with the aligned natural-language condition. The generator and evaluator are optimized separately: the generator determines the task-conditioned candidate distribution, while the evaluator scores candidates within that distribution.

At inference, the generator samples a candidate set $\mathcal{G}$ conditioned on $z_n$. The evaluator scores the candidates, and confidence and collision checks yield the valid set $\mathcal{G}_{\mathrm{valid}}$. The final grasp is selected by:
\begin{equation}
    g^{\star}=\operatorname*{arg\,max}_{g\in\mathcal{G}_{\mathrm{valid}}} f_{\varphi}(\mathbf{P},g,z_n).
\end{equation}
Together, the generator shapes the task-conditioned grasp distribution, while the evaluator selects the most suitable grasp under the same aligned language condition.

\section{Experiments}

We organize our experiments around three questions:
\begin{itemize}
    \item \textbf{Q1:} Does explicitly modeling functional part and grasp orientation improve task-compatible 6-DoF grasp generation over existing methods?
    \item \textbf{Q2:} How do orientation conditioning, Stage I prior learning, and Stage II language alignment contribute to overall performance?
    \item \textbf{Q3:} How well does LOD-Grasp generalize to unseen instruction formulations and real-world object instances not observed during training?
\end{itemize}

\subsection{Experimental Setup and Evaluation Metrics}

\paragraph{Experimental setup.}
Simulation experiments are conducted in Isaac Sim \citep{nvidia2026isaacsim} using a Franka Panda robot equipped with a parallel-jaw gripper. The main comparison covers six tool categories, including knife, hammer, brush, fork, spoon, and spatula, with two task conditions per category. Ablation and natural-language generalization experiments use a unified four-category setting consisting of knife, hammer, brush, and spoon. For fairness, all methods are evaluated using the same target objects, camera views, and task conditions. Each method takes the target object point cloud and a natural-language task instruction as input and outputs a final 6-DoF grasp. All training and experiments are conducted on a single NVIDIA GeForce RTX 5060 Ti GPU with 16 GB of memory.

\paragraph{Baselines.}
We compare LOD-Grasp with AnyGrasp, GraspGPT, ShapeGrasp, and GRIM, covering task-agnostic 6-DoF grasping, language-guided task-oriented grasping, and task-oriented grasping based on retrieval and alignment \citep{fang2023anygrasp,tang2023graspgpt,li2024shapegrasp,shailesh2026grim}. For fairness, all baselines use the same test inputs and evaluation protocol. To ensure a consistent task-level comparison, all methods are evaluated according to whether the final grasp satisfies the functional part and orientation constraints required by the intended manipulation.

\paragraph{Evaluation metrics.}
We evaluate grasping performance using five primary metrics: (1) Grasp Success Rate (GSR): the percentage of predicted grasps that stably grasp the target object; (2) Part Success Rate (PSR): the percentage that satisfy the target functional part constraint; (3) Orientation Success Rate at $30^\circ$ (OSR@30): the percentage whose approach direction deviates from the target semantic orientation by no more than $30^\circ$; (4) Part-Orientation Success Rate (POSR): the percentage that satisfy both the target functional part and orientation constraints; and (5) Task-Compatible Grasp Success Rate (TSR): the percentage of trials in which the grasp succeeds while satisfying both constraints. We additionally report the average end-to-end inference time under the same hardware configuration and timing protocol.

\subsection{Main Simulation Comparison}

\begin{table}[t]
\centering
{\small
\setlength{\tabcolsep}{1mm}
\begin{tabular}{lrrrrrr}
\toprule
Method & GSR & PSR & OSR@30 & POSR & TSR & Time (s) \\
\midrule
AnyGrasp & 88.69 & 54.17 & 33.33 & 16.67 & 14.88 & \textbf{1.07} \\
GraspGPT & 78.87 & 75.60 & 21.73 & 19.05 & 15.77 & 6.81 \\
ShapeGrasp & 87.50 & 95.83 & 41.67 & 41.67 & 37.50 & 19.16 \\
GRIM & 83.33 & 73.21 & 45.83 & 33.33 & 25.00 & 14.97 \\
\textbf{LOD-Grasp}
& \textbf{90.48}
& \textbf{96.13}
& \textbf{91.96}
& \textbf{89.88}
& \textbf{83.04}
& 2.54 \\
\bottomrule
\end{tabular}
}
\caption{Simulation results on six tool categories.}
\label{tab:sim_main}
\end{table}

\begin{figure}[t]
\centering
\includegraphics[width=\columnwidth]{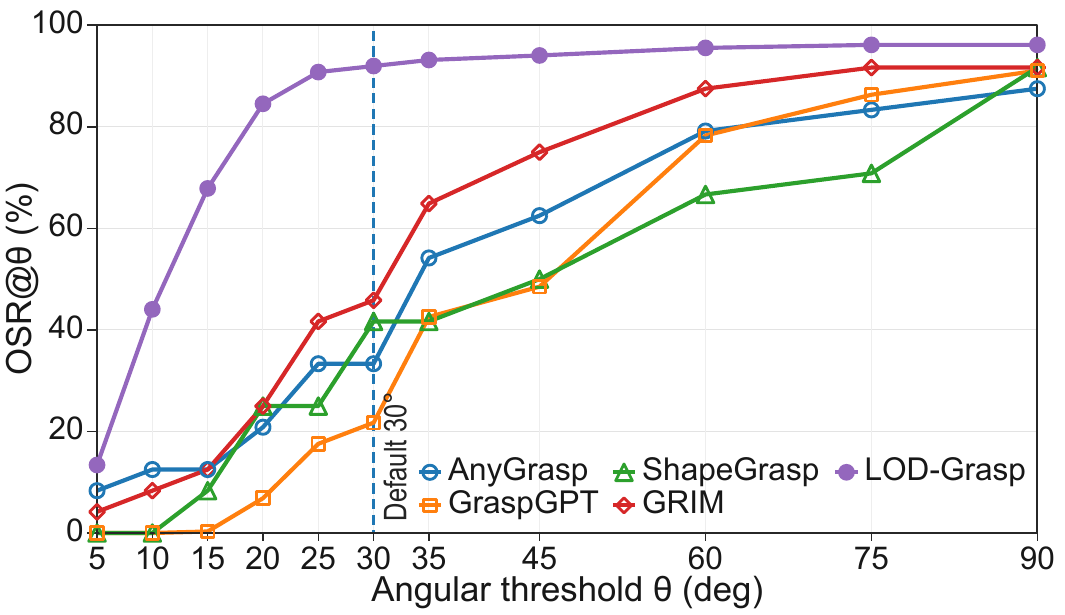}
\caption{OSR under different angular thresholds. The dashed line denotes $\theta=30^\circ$, as used in the main evaluation.}
\label{fig:threshold_sensitivity}
\end{figure}

Table~\ref{tab:sim_main} reports the quantitative results. LOD-Grasp performs best on all five success metrics. ShapeGrasp attains a comparable PSR of 95.83\%, versus 96.13\% for LOD-Grasp, but only 41.67\% POSR. ShapeGrasp uses GPT-4 to identify the task-relevant functional part and then estimates the grasp orientation from the geometry of the selected part \citep{li2024shapegrasp}. Since the same part may admit multiple orientations, accurate part localization alone does not ensure a task-compatible grasp. This gap highlights the value of task-relevant orientation annotations in POAGraspNet.

GraspGPT and GRIM expose another limitation: both rely on task-agnostic candidates followed by task-specific scoring, retrieval, or alignment \citep{tang2023graspgpt,shailesh2026grim}. Under viewpoint changes, the candidate set may contain no grasp with the required direction, forcing post-hoc selection to trade orientation alignment for grasp quality. This dependence on candidate coverage limits post-hoc selection in tasks requiring grasp stability and part-orientation consistency. In contrast, part-orientation conditioning guides LOD-Grasp toward the desired grasp distribution, indicating that such conditioning is critical for task-executable 6-DoF grasp generation. GRIM's large retrieval memory and additional retrieval and alignment steps also increase inference cost, whereas LOD-Grasp requires 2.54 s.

\paragraph{Orientation Threshold Sensitivity.}
A grasp is counted as orientation-correct when the angular deviation between its approach direction and the target semantic direction is no greater than the threshold $\theta$, with $\theta=30^\circ$ used in the main evaluation. We vary $\theta$ from $5^\circ$ to $90^\circ$ to examine the sensitivity to this choice. As shown in Figure~\ref{fig:threshold_sensitivity}, LOD-Grasp performs best across the entire range and exceeds 90\% OSR at $30^\circ$, after which the curve largely saturates. This early saturation indicates that most predictions are concentrated close to the target direction rather than merely falling within a loose tolerance. In contrast, GRIM improves rapidly only as the threshold is relaxed, suggesting that many retrieved grasps are coarsely but not precisely aligned. The curves gradually converge near $90^\circ$, where the loose criterion masks differences in orientation accuracy. Thus, the advantage of LOD-Grasp is consistent across thresholds and is most evident when precise directional control is required.

\subsection{Ablation Studies}

\begin{table}[t]
\centering
{\small
\setlength{\tabcolsep}{2pt}
\renewcommand{\arraystretch}{1.05}
\begin{tabular}{lccccc}
\toprule
Variant & GSR & PSR & OSR@30 & POSR & TSR \\
\midrule
w/o Orientation Cond. & 84.38 & 67.86 & 54.02 & 34.38 & 30.80 \\
w/o Stage I Prior & 75.45 & 60.71 & 45.09 & 25.89 & 20.09 \\
w/o Stage II Alignment & 91.96 & 52.23 & 66.96 & 35.71 & 34.82 \\
\textbf{Full LOD-Grasp}
& \textbf{93.75} & \textbf{99.55} & \textbf{94.64}
& \textbf{94.20} & \textbf{87.95} \\
\bottomrule
\end{tabular}
}
\caption{Ablation results.}
\label{tab:ablation}
\end{table}

Table~\ref{tab:ablation} evaluates orientation conditioning and the two-stage training design. Removing the orientation condition reduces TSR from 87.95\% to 30.80\%, while GSR declines only modestly. The model therefore remains capable of stable grasping but struggles to distinguish task-dependent directions. The concurrent decline in PSR further suggests that part and orientation are learned jointly. Removing Stage I causes a broader degradation, with POSR and TSR falling to 25.89\% and 20.09\%. This indicates that structured, low-ambiguity supervision is needed to establish a controllable grasp prior before introducing free-form language.

Replacing Stage II alignment with the frozen CLIP pathway preserves GSR at 91.96\%, close to 93.75\% for the full model, but sharply degrades the task-related metrics. The resulting failure therefore lies mainly in instruction grounding rather than physical graspability. Across all three ablations, TSR remains below 35\%, compared with 87.95\% for the full model. Together, these results show that orientation conditioning, prior learning, and language alignment play complementary roles in task-executable grasp generation.

\subsection{Natural-Language Generalization}

To evaluate whether Stage II generalizes beyond the original instruction formulations, we keep the object, task, scene configuration, and target part-orientation condition fixed while varying only the instruction wording. The evaluation covers four tool categories and eight object-task pairs. We construct three unseen test sets: synonym-based paraphrases, conversational requests, and compositional descriptions that combine the task intent with explicit part or handover cues.

\begin{table}[t]
\centering
{\small
\begin{tabular*}{0.88\columnwidth}{l@{\extracolsep{\fill}}cc}
\toprule
Instruction Setting & POSR & TSR \\
\midrule
Original & 94.64 & 87.05 \\
Unseen Synonym-based & 76.34 & 67.86 \\
Unseen Conversational & 54.02 & 43.75 \\
Unseen Compositional & 58.93 & 50.00 \\
\midrule
\textbf{Overall Unseen} & \textbf{63.10} & \textbf{53.87} \\
\bottomrule
\end{tabular*}
}
\caption{Unseen-instruction generalization results.}
\label{tab:language_generalization}
\end{table}

Table~\ref{tab:language_generalization} reveals clear differences among the three types of language variation. Synonym-based instructions retain the strongest performance, reaching 76.34\% POSR and 67.86\% TSR, indicating that Stage II handles lexical substitutions reasonably well. Conversational and compositional formulations cause larger drops, suggesting that longer or structurally different descriptions are more difficult to map into the learned condition space. Across all unseen formulations, LOD-Grasp obtains 63.10\% POSR and 53.87\% TSR on the test split, showing that Stage II generalizes beyond the original instruction templates, although broader linguistic variation remains challenging.

\subsection{Real-World Robot Experiments}

To evaluate LOD-Grasp in real-world settings, we deploy the simulation-trained model on a Franka Research 3 robotic arm without real-world fine-tuning. The system uses a parallel-jaw gripper and an Intel RealSense D435 RGB-D camera. We evaluate the same six tool categories and twelve task conditions as in simulation using unseen physical object instances, with ten trials per task. We use SAM 3 \citep{carion2025sam3} to segment the target object and FoundationStereo \citep{wen2025foundationstereo} to estimate a denser depth map before constructing the object point cloud.

\begin{table}[t]
\centering
{\small
\renewcommand{\arraystretch}{1.05}
\begin{tabular*}{0.90\columnwidth}{l@{\extracolsep{\fill}}cccc}
\toprule
Method & GSR & PSR & OSR@30 & TSR \\
\midrule
AnyGrasp  & 83.33 & 52.50 & 28.33 & 11.67 \\
GraspGPT  & 80.83 & 76.67 & 30.00 & 17.50 \\
ShapeGrasp & 95.00 & 69.17 & 19.17 & 18.33 \\
GRIM      & 84.17 & 57.50 & 40.00 & 25.83 \\
\textbf{LOD-Grasp}
& \textbf{98.33}
& \textbf{99.17}
& \textbf{92.50}
& \textbf{90.00} \\
\bottomrule
\end{tabular*}
}
\caption{Real-world results on unseen objects.}
\label{tab:real_robot}
\end{table}

Table~\ref{tab:real_robot} shows that LOD-Grasp transfers effectively to the real robot, attaining a TSR of 90.00\%, while all compared methods remain below 26\%. The gap between GSR and TSR is only 8.33 percentage points, substantially smaller than those of the baselines, indicating that most physically successful grasps also preserve the intended task constraints. Moreover, the PSR of 99.17\% and OSR@30 of 92.50\% suggest that the remaining errors arise mainly from directional precision and physical execution rather than part localization. Notably, OSR@30 remains nearly unchanged from simulation to the real world, increasing from 91.96\% to 92.50\% despite noisier and less complete point clouds. This consistency demonstrates that the learned orientation prior transfers reliably to unseen physical instances. In the remaining failures, we observed residual geometric incompleteness and motion-planning trajectories that contacted or displaced the object before grasp execution.

\section{Conclusion}

We present LOD-Grasp, a language-guided framework for 6-DoF task-oriented grasping. It first learns a controllable grasp prior from structured part--orientation conditions and then aligns free-form instructions with the learned condition space. To support this formulation, we introduce POAGraspNet, which links manipulation tasks to functional parts, task-relevant orientations, and grasp poses. Experiments in simulation and on a real robot show that explicit orientation modeling markedly improves task compatibility and transfers to unseen physical instances without real-world fine-tuning. These findings demonstrate that functional part localization alone is insufficient for many tool manipulation tasks; the grasp orientation must also match the intended operation.

\section*{Acknowledgments}
This work was supported in part by the National Natural Science Foundation of China under Grant U25A20473 and in part by the National Natural Science Foundation of China under Grant 62233011.

\bibliography{references}

\end{document}